\documentclass{article}

\usepackage{graphicx} 
\usepackage{authblk}
\usepackage[comma, super, sort&compress]{natbib} 
\usepackage[margin = 1in]{geometry}
\usepackage{xcolor}
\usepackage{soul}
\usepackage{textcomp}
\usepackage{booktabs}
\usepackage{multirow}
\usepackage{multicol}
\usepackage{amsmath}
\usepackage{mathtools}
\usepackage{lineno}
\usepackage{hyperref}
\usepackage{setspace}

\usepackage{algorithm}
\usepackage{algpseudocode}
\usepackage{caption}

\title{Embedding Highly Localized Weather Conditions into Electricity Demand Forecasting through Deep Learning}

\author[1]{Alexander Grun}
\author[1,2*]{Renee Obringer}

\affil[1]{Department of Energy and Mineral Engineering, Pennsylvania State University, University Park, PA 16802, United States}
\affil[2]{United Nations University Institute for Water, Environment and Health (UNU-INWEH), Richmond Hill, ON L4B 3P4, Canada}

\affil[*]{Corresponding author: obringer@psu.edu}

\date{}

\begin{document}

\maketitle

\begin{abstract}
Electricity demand is driven, in part, by heterogeneous local weather conditions, which are shifting under climate change. In order to ensure a reliable electric grid, it is imperative that system operators and management agencies account for climate change within their forecasts. However, accounting for these climate-induced shifts is challenging for US Balancing Authorities that need to account for highly localized conditions across large spatial extents. Aggregating these weather conditions before modeling, for example, has the potential to mask these signals, while attempting to forecast the local demand before aggregation is computationally expensive. Here, we present a data-centric framework based in a novel deep learning fusion model to predict electricity demand across US balancing authorities while preserving the critical local weather information. To demonstrate the applicability to demand forecasting, we conduct a retrospective and prospective demand analysis that shows how shifting weather conditions have already led to demand increases across much of the US and will continue to lead to increased demand in the future under climate change. Specifically, our fusion model achieves a mean absolute percentage error (MAPE) of 2.1\%–4.5\% within the observational period. Applying the model retrospectively reveals that climate change has already led to a marginal decrease in overall winter demand, while summer demand has risen 6\% regionally. Projecting the weather into the future, our model shows that this modest winter demand relief largely disappears and regional summer demand increases by more than 9\%. Overall, our results show that failing to account for shifting temperatures under climate change risks underestimating annual demand, putting the reliable electricity supply for over 15.9 million households at-risk for supply inadequacies without substantial investment into generation and transmission expansion.
\end{abstract}

\section*{Impact Statement}
Electricity demand is driven, in part, by heterogeneous local weather conditions, which are shifting under climate change. However, accounting for these weather conditions in demand forecasting is challenging for US Balancing Authorities that need to account for highly localized conditions across large spatial extents. Aggregating weather conditions before modeling, for example, has the potential to mask local signals, while attempting to forecast the local demand before aggregation is computationally expensive. Here, we present a data-centric framework based in a novel deep learning fusion model to predict electricity demand across US balancing authorities while preserving the critical local weather information. The results are directly relevant to grid planners, resource adequacy analysts, and policymakers navigating the compound pressures of climate change, electrification, and data center load growth.

\section*{Keywords}
Deep Sets; Climate Change Impacts; Grid Reliability; Electricity Demand Forecasting; Energy Systems Modeling

\section{Introduction}
Electricity demand is soaring around the world, as air conditioning, electric vehicles, data centers, and other power-hungry technologies become more commonplace\citep{staffell2018, webster2022, ugbehe2025, akdemir2025, chen2025}. These technical and economic aspects of electricity demand are being compounded by climate change, which is projected to lead to significant increases in electricity demand around the world\citep{damm2017, craig2018a, cronin2018, yalew2020, auffhammer2017}. The majority of this climate-induced increase in demand is being caused by rising demand for air conditioning\citep{obringer2022}, which is also being driven by changing economic conditions\citep{khosla2020}. These studies have demonstrated the importance of incorporating climate projections into electricity demand projections around the world.

Initial work in this area leveraged machine learning to investigate the climate-sensitive portion of electricity demand. For example, \citet{alipour2019} found that including moisture-related variables (e.g., dew point temperature) was critical for generating accurate predictions of demand, a finding that was further confirmed in additional studies\citep{maia-silva2020, mukherjee2019a, mukherjee2019, kumar2020a}. These studies, however, focused primarily on modeling the historical relationship between weather and electricity demand. To capture possible shifts in the future, many studies have turned towards projections. \citet{huang2025}, for instance, projected the electricity demand for Ireland based on climate change scenarios. Similarly, \citet{obringer2023b} evaluated the change in electricity consumption under climate change across US cities, while \citet{romitti2022} investigated the impact on cities globally. These studies found significant increases in electricity demand under climate change, largely due to rising temperatures, with similar results being published for a number of locations around the world, including the US\citep{ralstonfonseca2019, raymond2019}, China\citep{fan2019}, the UK\citep{staffell2018}, Brazil\citep{trotter2016}, and Sub-Saharan Africa\citep{van-heinsackey2022}. 

Despite this overwhelming evidence demonstrating the significant impact of climate change on electricity demand, in the United States, the Balancing Authorities (BAs), which are in charge of ensuring that the generation and transmission infrastructure in certain regions is able to meet the demand, often do not include this information in their models\citep{lee2022a, mantegna2026, danis2025}. In fact, these organizations are often reliant on historical weather conditions\citep{ercot2025, pjmresourceadequacyplanningdepartment2025a}, limiting their ability to fully capture the uncertainty of future climatic conditions and the impact that potential changes will have on the demand structure. Already, recent extreme events have exposed existing grid reliability issues, including the CAISO rolling blackouts during a 2020 heatwave\citep{caiso2021} and the widespread system failure during Winter Storm Uri in 2021\citep{doss-gollin2021, lee2022}. These extreme events are likely to continue to get worse under climate change\citep{aghakouchak2020, udall2017, dosio2018, moftakhari2019, tripathy2023a}, creating further reliability issues for the electricity system. 

In this sense, there remains a disconnect between how electricity system operators evaluate system reliability and what the recent literature indicates is a best practice. There are a number of challenges associated with integrating climate change into existing demand forecasting models. First, the weather conditions across a BA are highly heterogeneous, depending on the local land use/land cover, geography, and overall climate zone. This heterogeneity presents a challenge for forecasting BA-wide demand, as simply aggregating these weather conditions might mask critical differences or extreme events. Second, many published studies focused on the climate-energy nexus integrate general circulation models (GCMs) into existing models\citep{obringer2020, reyna2017, burleyson2025, burleyson2020}. By incorporating the latest projections from the Intergovernmental Panel on Climate Change (IPCC), these published models can provide representative projections of climate-sensitive demand under a few pre-defined warming scenarios. However, these models are difficult to downscale to the higher resolutions necessary for demand forecasting and the variables relevant to energy systems models are not always easily extracted from the output\citep{craig2022, doss-gollin2023, eyring2024, buster2024}. This has created a challenge for system operators that recognize the need to integrate future projections into their models, but have limited tools available to do that without grappling with GCM-derived outputs or masking the heterogeneous weather conditions through aggregation. Thus, there is a need to explore novel approaches that can solve this engineering challenge and accurately predict the electricity demand at the BA level without masking local weather conditions or relying on complex GCM-derived outputs. 

Here, we offer a scalable framework which ensures high geographic resolution through a deep learning neural network. By applying a Deep Set (DS) architecture\citep{zaheer2018a}, we are able to keep high-fidelity weather conditions intact and create a model to predict electricity demand across the US. We demonstrate the applicability to long-term planning challenges through a retrospective and prospective demand analysis. The novelty of this work lies in the use of data-centric deep learning to solve a practical problem in electric grid reliability. Further, the framework presented here can be applied at different scales, from intra-BA zones and nodes to country-wide analyses outside the US. Below, we detail our proposed deep learning methodology, followed by the results and discussion of this method when applied to US Balancing Authorities when considering historical, present, and future weather conditions. 

\section{Methods}

\subsection{Data Description}
In this study, the data we collected can be categorized into two main categories: response and predictor variables. The response variable is the daily electricity demand for each BA from 2016–2023; this is the variable we are interested in predicting with our deep learning framework. To make develop this predictive framework, we obtained weather, demographic, and temporal variables to be used as the predictors. Here, the weather variables capture climate sensitivities, the demographic variables influence total demand, and the temporal variables can be used to represent broad economic signals.

Specifically, the demand data were published by \citet{ruggles2020}, who created a cleaned version of the US Energy Information Administration's Form 930 database\citep{usenergyinformationadministration2025a}. The weather data were obtained from the North American Regional Reanalysis (NARR)\citep{mesinger2006}. In particular, we collected data for air temperature, dew point temperature, downward shortwave solar radiation, wind speed, and precipitation. With the exception of precipitation, which was totaled, all weather variables were averaged to daily mean values. Demographic data focused on the population across the BAs, which was collected from the US Census Bureau\citep{uscensusbureau2026}. In particular, we considered both population and population density in our analysis. Finally, to capture broad economic signals, such as standard work weeks and holidays, we generated several temporal features. These included a a binary weekend indicator and six sine and cosine enumerations of weekly, monthly, and annual cycles. The predictor data were collected for both the present period (2016–2023) and the historical period (1986–1993), with the latter to be used to conduct a retrospective analysis.

\subsection{Data Pre-Processing}\label{s-datapreprocess}

\begin{figure}[!b]
    \centering
    \includegraphics[width=\linewidth]{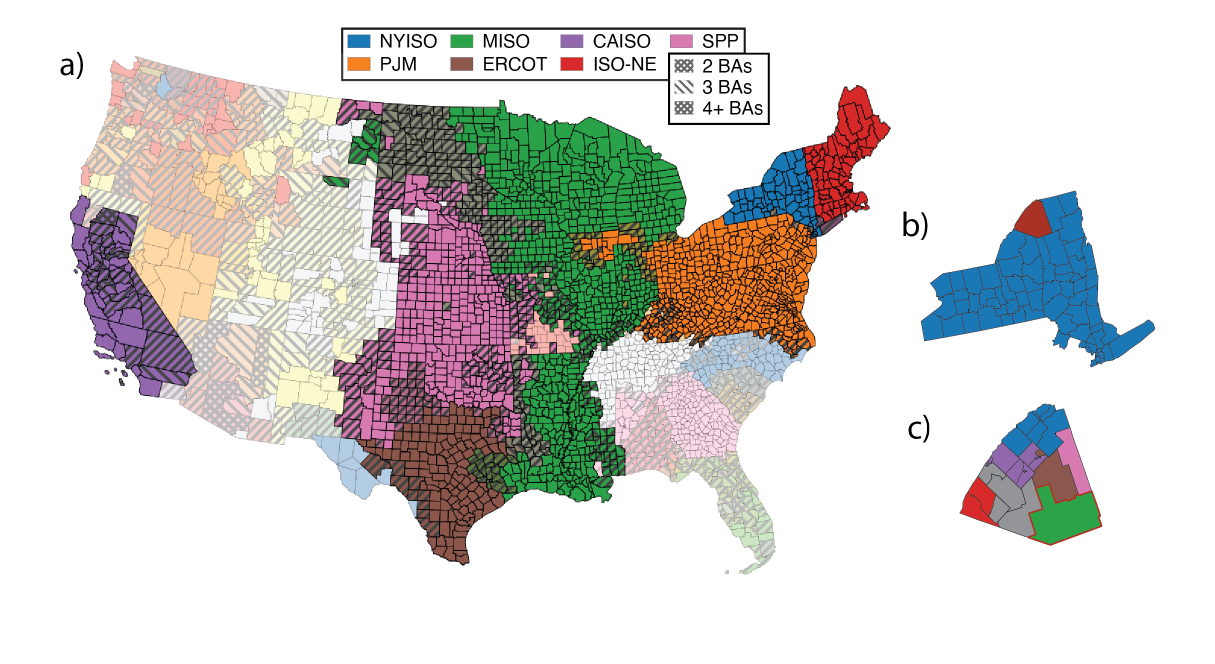}
    \caption{Overview of the data pre-processing process, showing a) a map of the US with the seven major BAs highlighted; b) an example of how we go from a BA (here, NYISO) to (c) a county with multiple census tract groups.}
    \label{fig:Map}
\end{figure}

Prior to conducting the analysis, we pre-processed the data to ensure spatial and temporal continuity across the variables. The first step in this process was to standardize the census tract map, given that tracts can change with each new census. To create a standard map, we collected map vintages for 2019, 2020, and 2023 to span all boundary changes within the modeling period (2016–2023). We then oriented each map vintage to the 2019 boundaries and computed the area overlap of new tracts onto the 2019 boundaries. Any overlap that was below 0.01\% area was discarded to minimize the noise in the dataset. A final lookup table was constructed which records how to redistribute populations from 2020–2023 to the 2019 boundaries. Once the annual tract-level populations were aligned, monthly values were interpolated using between-year linear regression. 

Once we had a unified map of census tracts, we assigned each tract to a BA based on published service territories. Tracts were assigned based on a nearest-neighbor approach using the centroid of each tract. Note that there were tracts that crossed multiple BA boundaries. For these tracts, we assigned them to all overlapping BAs. We followed a similar process to assign weather variables to each track. In particular, we used the nearest-neighbor approach to align the NARR grid cells (approximately 32 km$^2$) to the census tract centroids. Given that many census tracts are smaller than the NARR grid cells, we consolidated tracts that had the same weather, county, and BA into census tract groups. Within each group, we recalculated population and population density for the analysis. This process of going from BAs to census tract groups is shown in Figure~\ref{fig:Map}.

Finally, to integrate the demand data, we converted total daily demand to per capita demand based on the total population of the BA. It should be noted that only 54 BAs are included in the dataset published by \citet{ruggles2020}, which reduced the number of BAs considered in this study compared to the actual number in the US. Critically, we did not downscale the demand to the census tract-level. In this sense, we are able to predict the BA-wide demand based on highly localized weather and demographic variables, maintaining the computational tractability and providing a more efficient framework for practical use. 

\subsection{Model Development}
In this study, we leveraged two deep learning algorithms---a Deep Set (DS) and a Multilayer Perceptron (MLP). First, we applied these algorithms in isolation, then, we developed a novel fusion architecture that combined the two algorithms. The overview of these two methods is shown in Figure~\ref{f-methods}. See Supplementary Table S1 for a more detailed overview of the model parameters. 

\begin{figure}[!b]
    \centering
    \includegraphics[width=1\textwidth]{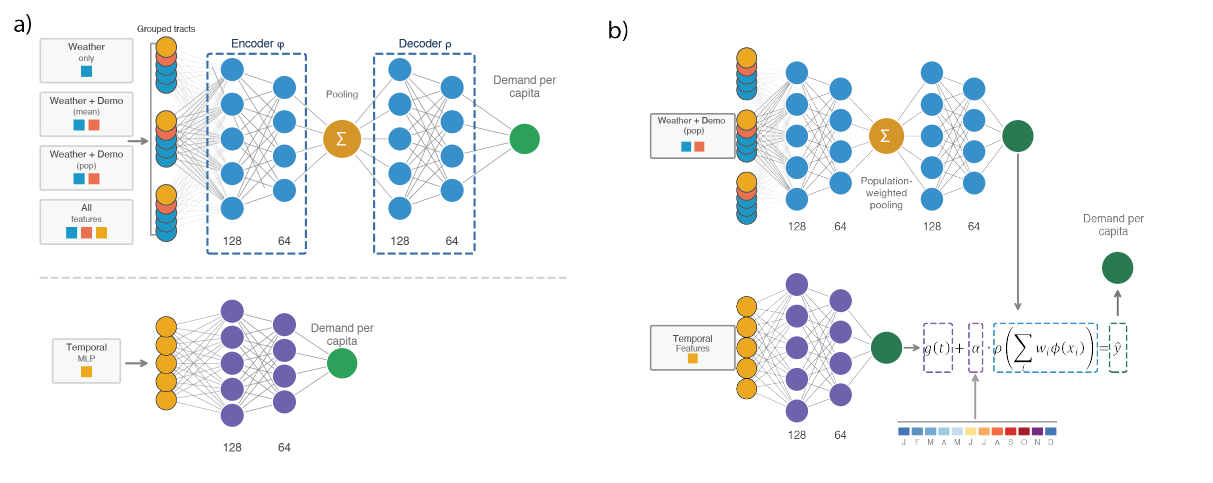}
    \caption{a) Architecture of the Deep Set (DS) model and a stand-alone temporal multilayer perceptron (MLP). The DS encoder-decoder processes tract-level inputs through a summation pooling operation, while the MLP operates on BA-level temporal features alone. b) Architecture of the Fusion model, in which the population-weighted DS weather stream and the MLP stream are combined through a learned monthly weighting term $\alpha$.}
    \label{f-methods}
\end{figure}

The goal of this study is to predict BA-wide demand from highly localized weather data. To deal with this mismatch in scales, there is a need to leverage methods that do not mask local effects or rely on computationally inefficient local model runs that are aggregated in post-processing. Deep Sets (DS) excel at this task by balancing local effects with larger predicted outcomes. In particular, rather than collapsing inputs before learning, DS models leverages a shared encoder to map each tract's features into a latent embedding, then use a pooling operation to aggregate those embeddings into a single BA-level representation. Finally, a decoder will map that representation to a daily per capita demand estimate. Following the original formulation \citep{zaheer2018a}, the operation is expressed in Equation~\ref{eq:deepset}.

\begin{equation}
f\left({x_1, x_2, \dots, x_n}\right) = \rho\left(\sum_{i=1}^{n} \phi(x_i)\right)
\label{eq:deepset}
\end{equation}

\noindent where $\phi$ is the shared encoder that maps each grouped tract's weather, demographic, and temporal features into a latent embedding, and $\rho$ is a decoder. 

Our initial model leveraged a DS and an MLP in isolation, as shown in Figure~\ref{f-methods}a. Once these algorithms had been effectively applied, we developed a novel fusion of the two, shown in Figure~\ref{f-methods}b. By developing this fusion model, we were able to route the temporal features, which are constant across the BA, through a dedicated MLP. This not only optimizes the modeling approach, as less features need to be encoded at the census tract-level, but also reduces the potential for masking effects that might be caused by coding BA-wide temporal features into the highly localized census tract groups. This fusion model can be mathematically represented by Equation~\ref{eq:fusion}.

\begin{equation}
    \hat{y} = \underbrace{g(t)}_{\text{baseline demand}} +
    \underbrace{\alpha_m}_{\text{monthly weight}} \cdot
    \underbrace{\rho\!\left(\sum_{i=1}^{n} w_i \,
    \phi(x_i)\right)}_{\text{weather correction}}
    \label{eq:fusion}
\end{equation}

\noindent where $g(t)$ is the Temporal MLP output, $\alpha$ is a learned monthly scalar vector, and $w_i$ is population-weighted pooling. By having the decoder $\rho$ act upon a population-weighted pooled matrix, population as a feature can be removed reducing some learning burden. With the addition of $\alpha$, the seasonal variation from the DS is given more flexibility.

To train the models, the dataset was separated into six years for the training set, one year for the validation set, and one held-out year for the test set. We then used seven-fold cross validation with this training and validation data, with each year being used for validation once. The test set was kept completely separate from the other data to use for evaluating the generalizability of this model. To this end, we chose a non-random test set that was comprised of the the most extreme months in the record (e.g., February 2021 during Winter Storm Uri). Specifically, we identified the months with documented demand disturbances (e.g., when power outages lead to lower demand than what would have occurred under normal operating conditions) and added them to the test set across all BAs. Additional months from other years were selected to ensure broad interannual coverage.

Model performance is subsequently evaluated using $R^2$ to measure variance captured, normalized root mean square error (NRMSE) to quantify prediction error relative to each BA's demand range, and mean absolute percent error (MAPE) to express average error as a percentage of observed demand.

\subsection{Retrospective and Prospective Demand Analysis}
Once the model was trained on observed data from the present period (2016-2023), we applied it to conduct a retrospective analysis of how demand has already changed and a prospective analysis of how it might change in the future, given different weather conditions. To do this, we first identified the periods of interest---a historical period (1986-1993) and a future period (2046-2053). In our historical analysis, we processed the weather data from the NARR database, as discussed in Section~\ref{s-datapreprocess}, but kept the population and temporal data from the present period. In this sense, we were able to model the present period's electricity demand under a scenario in which the climate had stabilized 40 years ago, effectively conducting a retrospective analysis. 

Then, to conduct the prospective analysis, we performed a delta shift method for each grouped tract where directional trends between the past to present period were captured and added to the present period to create an estimate for future weather conditions without running any GCMs. Specifically, for each calendar month, we ranked the historical and present days from coldest to hottest. We then computed the difference between the coldest present day and coldest past day, which we then continued through all thermal ranks. We fit a quadratic polynomial to the differences via least squares, yielding a smooth response curve that captures changing sensitivity across the month, but enforces an interpretable shape that avoids overfitting. We kept this thermal order rank across the non-temperature weather variables to ensure that adjustments applied to the hottest days reflect conditions that accompanied those high temperatures, rather than days when each variable independently peaked.

The future weather conditions were then generated by adding the fitted polynomial to each grouped tract's present-period weather. Physical realism was enforced through post-transformation constraints. Specifically, we removed negative values for precipitation, solar radiation, and wind speed, and added an upper bound to dew point temperature that was determined by the air temperature. The result was a single deterministic realization of future weather conditions per BA that reflects the same spatial resolution as both the past and present datasets. We then ran our fusion model to assess how these future weather conditions might impact electricity demand, given the present period's demographic and temporal variables. 

\section{Results}

\subsection{Model Performance}

\begin{figure}[!b]
    \centering
    \includegraphics[width=1\textwidth]{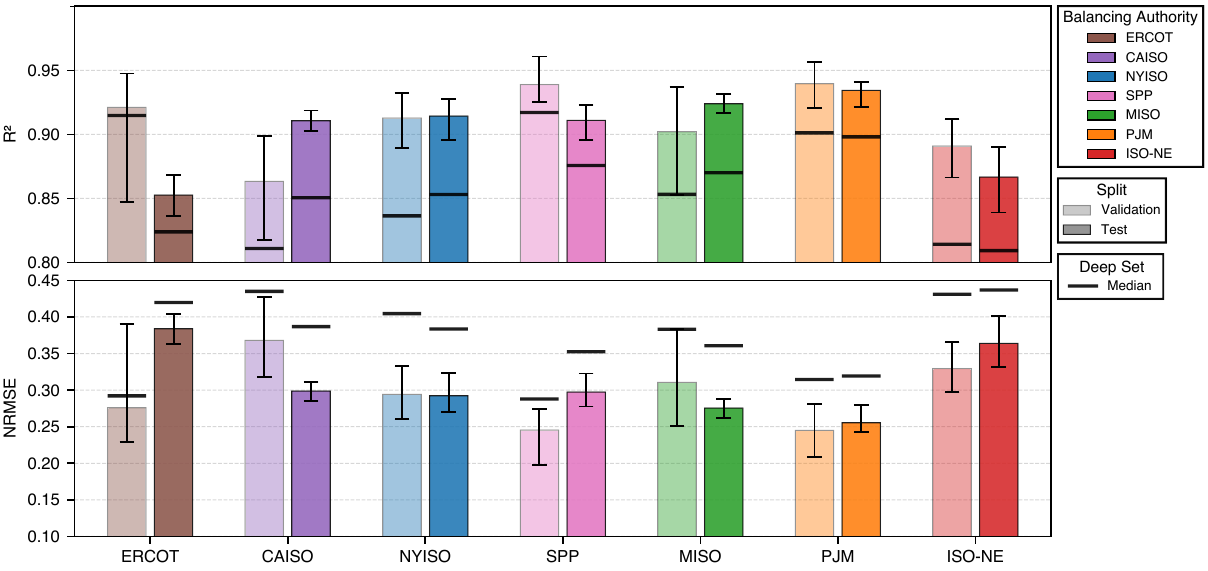}
    \caption{Average cross-validated $R^2$ and NRMSE for the Fusion model across all seven ISOs, compared against the best-performing isolated Deep Set (see Supplemental Figure \hl{S1} for complete DS and MLP model performance). Lighter colors represent the validation set (used in training) and darker colors represent the held-out test set. Error bars show the variation between different cross validation runs, with the black bar representing the median isolated Deep Set result.}
    \label{fig:Fusion}
\end{figure}

To investigate the ability of the DS-MLP Fusion model, we calculated the $R^2$ and NRMSE across all 7 training folds. The results of the Fusion model, compared with the best isolated DS model, are shown in Figure~\ref{fig:Fusion}. Note that the results from the isolated DS and MLP models are shown in Supplemental Figure S1. In particular, when compared to the isolated DS model, the Fusion model had lower validation and test NRMSE by an average of 0.120 and 0.117, and increased $R^2$ an average of 0.089 and 0.084 respectively. An increase of 0.089 in $R^2$ corresponds to a 34\% improvement in explaining the variance of the model, indicating that the data is being better fit by the Fusion model. Further, the test $R^2$ surpasses 0.85 for all models, indicating that separating the temporal and weather streams is particularly meaningful given that the test set is composed of months with significant demand outliers. In terms of the NRMSE, all the ISOs are performing better than the isolated DS model, although CAISO and MISO do have a single cross-validation run that resulted in an NRMSE that was more in line with this model. Interestingly, these are also the two ISOs that have lower test errors than validation errors. Given that the test set was completely held out and designed to have some of the most extreme months in the dataset, it is surprising that the these regions had better-performing test runs. However, it is likely that since the test set was comprised of months that were extreme in different BAs, it is possible that CAISO and MISO did not have any demand disturbances in this dataset, making them more likely to have accurate predictions. 

\begin{table}[h]
    \centering
    \begin{tabular}{c|c}
         ISO & MAPE (\%) \\
         \midrule
         ERCOT & 4.5 \\
         CAISO & 3.6 \\
         NYISO & 3.5 \\
         SPP & 2.9 \\
         MISO & 2.1 \\
         PJM & 2.8 \\
         ISO-NE & 4.2 \\
    \end{tabular}
    \caption{MAPE values across the entire reconstructed time series for each ISO.}
    \label{t-reconstruction}
\end{table}

To evaluate how the predicted demand from the held-out test set compared against the recorded demand, we reconstructed the entire time period and calculated the MAPE. The results from this reconstruction are shown in Table~\ref{t-reconstruction} and in Supplementary Figure S2. Specifically, Table~\ref{t-reconstruction} shows that MAPE ranges from 2.1\% in MISO to 4.5\% in ERCOT. ERCOT's large MAPE is driven by the deviation caused by Winter Storm Uri in February 2021, during which the Fusion model over-predicts the demand (see Supplementary Figure S2). This over-prediction is, however, expected, since ERCOT's demand should have been higher, but massive outages prevented people from using electricity as they would have under normal operating conditions. SPP and MISO also experienced extreme cold-driven demand surges during Uri, but with minimal outages. In these cases, the model correctly predicted the demand. 

\subsection{Retrospective and Prospective Demand Analysis}
Given the improved model performance of the Fusion model, discussed above, we leveraged this model to investigate the climate-induced shifts in demand through a retrospective (1986-1993) and prospective (2046-2053) demand analysis. As a confirmation that the model is picking up on the temperature-demand response, Supplementary Figure S3 highlights the characteristic u-shaped curve, where both extreme cold and extreme heat drive elevated consumption. ERCOT and SPP exhibit the deepest curves, reflecting the strongest demand sensitivity to temperature extremes. Across the ISOs, peak temperatures in the historical period never exceed those in the present period, though in some regions, the hottest days are comparable. For future weather, however, all regions experience temperatures higher than the present-period, as expected. The largest tail distributional shifts appear in ERCOT, CAISO, and SPP, where both the frequency and magnitude of high-temperature days increase most substantially. 

\begin{figure}[!t]
\centering
\includegraphics[width=1\linewidth]{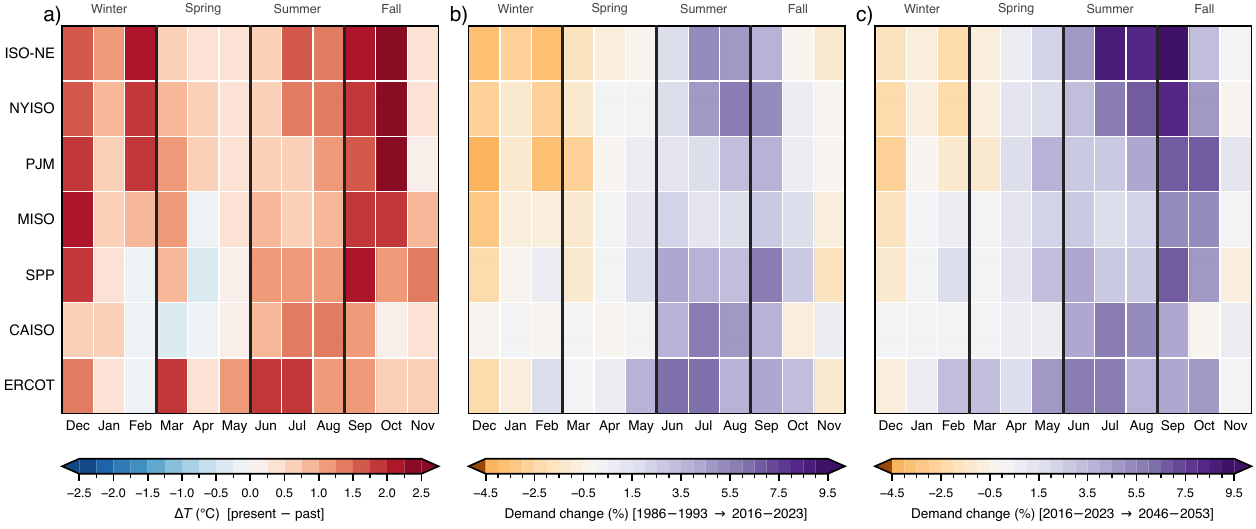}
\caption{a) Monthly population-weighted mean temperature changes across the seven BAs for both the past-present and present-future periods, which are identical. b) percent change in modeled per capita demand for the past-present period. c) percent change in modeled per capita demand from the present-future period.}
\label{fig:heatmap}
\end{figure}

Overall, there are significant shifts in demand under warmer temperatures across all BAs, as shown in Figure~\ref{fig:heatmap}. In fact, these shifts are already noticeable compared to the retrospective analysis, with 77 of 84 combinations showing higher temperatures in the present relative to the historical period (Figure~\ref{fig:heatmap}a), with subsequent changes in demand, particularly in the summer and fall seasons (Figure~\ref{fig:heatmap}b). For example, compared to the historical period, warmer winters in the present period reduced demand in 18 of 21 winter BA-month combinations. In the Northeast, PJM, NYISO, and ISO-NE each recorded winter demand reductions up to 4.2\%. In the spring, the modeled demand shifts are relatively modest, as temperature increases remain within a range where neither heating nor cooling loads respond strongly. The summer months, however, show the largest impacts, as all 21 summer BA-month combinations show higher demand from warming. ERCOT experiences the most change, with July and June each exceeding 6\% demand growth, while July in ISO-NE and August in NYISO, both exceed 5.5\%. This trend continues into the fall season, with September showing elevated demand across all ISOs. That said, October appears to be an inflection point that separates the summer increase from the winter decrease. In these late-fall months, rising temperatures reduce heating demand, but in October, the higher temperatures require more cooling loads for five of the ISOs. In totality, the modest winter demand reductions the grid has seen are sizably overshadowed by persistent increases in cooling needs during summer and early-fall months.

\begin{figure}[!t]
\centering
\includegraphics[width=1\linewidth]{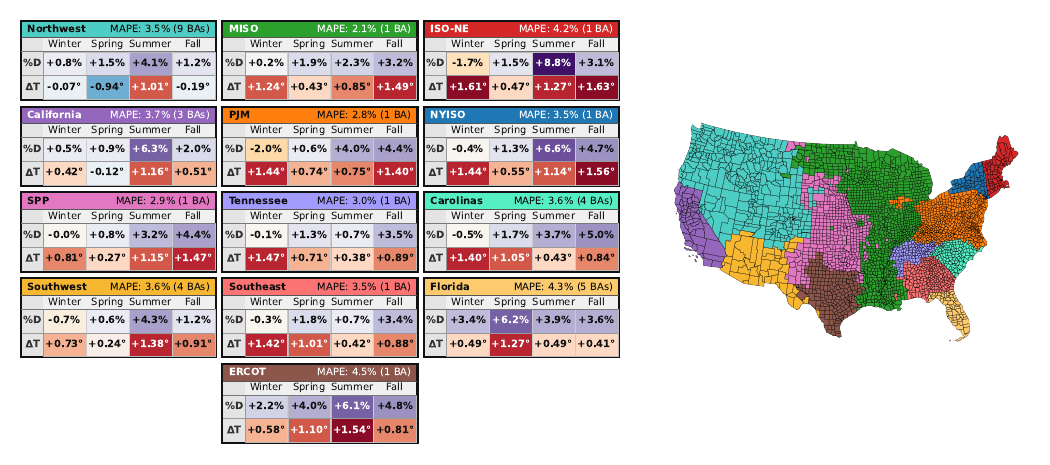}
\caption{The tables show the seasonal \% demand and average temperature changes by the EIA designated region for 2046–2053.}
\label{fig:CONUS}
\end{figure}

In the prospective analysis (Figure~\ref{fig:heatmap}c), these observed shifts are amplified across the BAs, alongside emergent patterns characteristic with more extreme climate change. In these future projections, winter demand reductions largely disappear, with only 12 of 21 BA-month combinations showing decreases and the largest single reduction falls to 2.8\% in PJM. Spring, which was nearly neutral in the past-present changes, shows moderate demand increases in 18 of 21 combinations, indicating that springtime temperatures will be closely aligned with present-day summer temperatures. That being said, the most consequential shifts occur in summer and fall, and particularly in the northeast. ISO-NE would face demand increases of 8.6\%, 8.5\%, and 9.1\% in July, August, and September respectively, while NYISO would face an 8.2\% increase in September. Further, October no longer resembles a transition, as higher temperatures lead to significant demand increases across every BA except CAISO. Given that CAISO did not experience significant warming during October (Figure~\ref{fig:heatmap}a), it is expected that they will maintain their current climate-sensitive demand levels.

Extending the modeling to the remaining BAs outside the seven ISOs, further highlights the impact of warmer temperatures. Figure~\ref{fig:CONUS} shows projected seasonal demand changes for 2046–2053 across the entire contiguous US, accounting for 33 of the largest BAs and grouped based on EIA regions. 
New regions including Tennessee, the Carolinas, and the Southeast, all had similar temperature trajectories. The large increases in winter temperature slightly bring down demand for all three, while the small summer temperature increases only significantly impact the Carolinas. Interestingly, temperature increases in fall result in a much larger impact than in summer. In going further south, Florida faces significantly elevated demand across all seasons, with a 6.2\% increase in spring alone. Although warming in winter often leads to a reduced demand, this does not pertain to Florida, which already experiences winter cooling demands. In the Southwest, large summer temperature increases are second only to Texas, and elevated temperatures raise demand by more than 4.3\%. In the Northwest, however, the national pattern of heating is lost as three seasons experience negative temperature differences. Despite this, all seasons still see increased demand, with a meaningful increase of 4.1\% during summer. 

\section{Discussion}
The goal of this study was to investigate the impact of localized weather from individual census tracts on influencing total demand at the Balancing Authority-level. Using publicly available data for electricity demand and weather, we built a novel deep learning framework that can efficiently consolidate the highly localized data into a BA-wide prediction without losing information during the aggregation phase. Further, we investigated the impact of climate change through a retrospective and prospective analysis of electricity demand. Our analysis demonstrated two key findings: (1) the novel DS-MLP Fusion model has strong predictive performance and can capture the climate-sensitive demand without sacrificing computational tractability; and (2) climate change has already led to increased demand across US BAs, a trend that is likely to continue into the future. 

In particular, our novel Fusion model combined a Deep Set with a Multilayer Perceptron to accurately predict BA-wide electricity demand. Critically, the structure of the Deep Set allows for the inclusion of highly localized information to predict the demand at a much lower spatial resolution. This ability to capture mismatching scales eliminates the need for weighting techniques, such as population- or density-based, that are common in other BA-wide demand predictions\citep{mcgrath2022a}. This creates additional flexibility for including other sectors (e.g., water) that are connected to the energy system, as well as the ability to extend the model to other regions or countries. Finally, the model is computationally efficient and, once trained, easily deployed in practice for updating projections of future demand given changing climatic conditions or population demographics. Leveraging this model could improve the reliability of our electricity system under climate change by providing fast, accurate representations of possible futures.

However, it should be noted that, in this study, we considered only a single snapshot of possible future weather that was directly connected to the observed trend of the last 30 years. That is, we measured the shift in weather variables from the historical period to the present and applied an identical trend to project conditions into the future, relative to the present period. This statistical shift represents a conservative future climate estimate that assumes a monotonically increasing trend for future warming, ignoring the possibility of an accelerating or decelerating trend. Thus, our results can be viewed as an estimate of future warming that does not account for major increases or decreases in emissions over the next 30-years. Further, we maintained present-level population and temporal variables for both the historical and future analyses, which allowed us to isolate the climatic impacts on the electricity demand. Based on these climatic adjustments, our model projects that climate-driven demand across the country will surge by over 19 GW during future summers (see Supplementary Table S2 for remaining seasonal results). That is enough capacity to support the electricity needs of 15.9 million homes annually, over half the size of PJM's service territory. 

Additionally, by conducting a retrospective analysis, we were able to demonstrate the impact of climate change that has already occurred. That is, when we assumed that everything remained as it was between 2016 and 2023, but the climate had stabilized in the 1980s, we found that electricity demand would have been significantly lower under these counterfactual conditions. In fact, our model indicated that the summertime demand has already increased by 9.4 GW due to climate change since the historical period (see Supplementary Table S2 for the results from non-summer seasons). Given that the US has primarily met this increasing demand with carbon-intensive energy generation, this increase in demand has led to an additional 31.9 metric tons of CO$_2$ being emitted per year, exacerbating climate change and making it more likely that we will continue to see increased climate-sensitive demand in the future. Moreover, as economic activity becomes more computationally intensive and electrification trends persist, the risk of underestimating the baseline energy demand grows with it. 

\subsection{Limitations and Opportunities for Future Work}
While this study succeeded in investigating the impact of local weather on larger BA-wide electricity demand, there are a few limitations of this work that can be expanded upon in future analyses. First, in this study, we modeled the changing demand at a daily resolution, but peak hourly demand represents a critical metric for BAs to ensure that they can meet the demand at all times. Our decision to use daily aggregates simplified training enough to model all BAs individually while maintaining computational tractability, but it obscures this peak demand analysis. Additionally, as more renewable energy is added into the grid, this peak demand becomes a crucial component of predicting net load (e.g., the demand minus the renewable energy output) that needs to be met in near-real-time. Without understanding of how the climate will impact these higher resolution demand periods, it is difficult to leverage this model for true resource adequacy planning. Future work may focus on optimizing our architecture to facilitate more high resolution analyses without losing any computational efficiency. 

An additional limitation is the simplification of future climate estimations. Specifically, the rank-aligned delta method shifts weather without altering the frequency of extreme days or accounting for the physics of the atmospheric system. Given that GCMs project more climate volatility in the future, it is likely that our analysis represents a highly conservative estimate for future climate-sensitive demand. Future work may aim to use GCMs for a more physics-informed approach, but the difficulty downscaling GCMs to the spatial and temporal scales of this study presents a separate challenge that was outside the scope of this analysis. Further, extreme events (e.g., heatwaves) already strain the electric grid by impacting both generation technology and the demand structure. Accounting for these events is important for long-term planning, but was not considered in our prospective analysis. There is an opportunity, however, to expand this work to account for these events, particularly if paired with a more intensive GCM-based analysis.

\section{Conclusion}
In this study, we leveraged a deep learning approach to investigate the shifts in electricity demand across US Balancing Authorities (BAs) based on highly localized weather conditions at the census tract-level. The results showed that our novel Fusion model, which coupled a Deep Set model with a Multilayer Perceptron, was able to accurately predict this BA-wide demand while preserving the local weather conditions and maintaining computational tractability. Specifically, our framework demonstrated good model performance and producing accurate predictions across all BAs. Further, we demonstrated the ability of this model to conduct retrospective and prospective demand analyses by investigating the impact of past and future weather on the electricity demand. The results indicate that there has already been a significant increase in electricity demand compared to the historical period (1986-1993) caused by climate change alone, with increases likely to continue into the future without climate change mitigation. In particular, our model indicated that warming has already increased demand in some regions by more than 6\%, with future demand projected to increase by 9\% regionally in the next 30 years, if the current warming trend continues. Given that many BAs are resampling of historical weather conditions to inform future demand estimates, it is likely that the US electric grid is unprepared for future climate-induced shifts in demand. With mounting pressure from electrification and data center growth, forward-looking energy system planning can no longer treat historical weather as a reliable proxy for the future conditions.

\section*{Acknowledgments}
The authors would like to acknowledge support from the John and Willie Leone Family Department of Energy and Mineral Engineering, as well as the Earth and Environmental Systems Institute at the Pennsylvania State University.


\section*{Data Availability}
The raw data used in this study are available from publicly available sources\citep{ruggles2020, usenergyinformationadministration2025a, mesinger2006, uscensusbureau2026}. Processed data are available on Zenodo (DOI: 10.5281/zenodo.20596760; URL: \url{https://zenodo.org/records/20596761}).

\section*{Funding Statement}
This work received no specific grant from any funding agency, commercial or not-for-profit sectors.

\section*{Competing Interests}
The authors declare none.


\bibliographystyle{unsrtnat}
\bibliography{mybib}

\end{document}